\documentclass[10pt,letterpaper]{article}

\usepackage[utf8]{inputenc}
\usepackage[T1]{fontenc}
\usepackage[letterpaper,top=0.90in,bottom=0.90in,left=1.0in,right=1.0in,headheight=18pt,headsep=16pt]{geometry}
\usepackage{amsmath}
\usepackage{newpxtext,newpxmath}
\usepackage{microtype}
\usepackage{graphicx}
\usepackage{booktabs}
\usepackage{array}
\usepackage{tabularx}
\usepackage{multirow}
\usepackage{xcolor}
\usepackage[authoryear,round]{natbib}
\usepackage{titlesec}
\usepackage{caption}
\usepackage{fancyhdr}
\usepackage{placeins}

\definecolor{nomusnavy}{HTML}{09182E}
\definecolor{nomusteal}{HTML}{1D8280}
\definecolor{nomustealdark}{HTML}{146361}
\definecolor{nomusrule}{HTML}{CBD5E1}
\definecolor{nomusmuted}{HTML}{64748B}

\usepackage[colorlinks=true,linkcolor=nomustealdark,citecolor=nomustealdark,urlcolor=nomustealdark]{hyperref}

\renewcommand{\arraystretch}{1.15}

\titleformat{\section}{\large\bfseries\raggedright}{\thesection}{0.75em}{}
\titleformat{\subsection}{\normalsize\bfseries\raggedright}{\thesubsection}{0.75em}{}
\titlespacing*{\section}{0pt}{14pt plus 3pt minus 2pt}{5pt plus 1pt}
\titlespacing*{\subsection}{0pt}{10pt plus 2pt minus 1pt}{3pt plus 1pt}

\renewcommand{\headrulewidth}{0.4pt}

\renewcommand{\headrule}{\hbox to\headwidth{\color{nomusrule}\leaders\hrule height \headrulewidth\hfill}}

\fancypagestyle{firstpage}{
  \fancyhf{}
  \fancyfoot[C]{\small\color{nomusmuted}\thepage}
  \renewcommand{\headrulewidth}{0pt}
  
}

\newcommand\blfootnote[1]{%
  \begingroup
  \renewcommand\thefootnote{}\footnote{#1}%
  \addtocounter{footnote}{-1}%
  \endgroup
}

\begin{document}
\thispagestyle{firstpage}

% Top-left logo + top-right date + thin gray rule (Qwen3 / DeepSeek style)
\vspace*{-18pt}
\noindent
\begin{minipage}[c]{0.60\textwidth}
  \includegraphics[height=0.76cm]{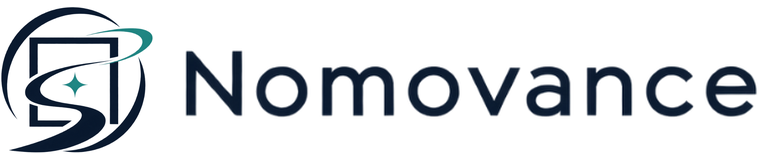}
\end{minipage}%
\hfill
\begin{minipage}[c]{0.35\textwidth}
  \raggedleft
  \small\color{nomusmuted}2026-12-15
\end{minipage}
\par\vspace{5pt}
\noindent{\color{nomusrule}\rule{\textwidth}{0.6pt}}
\par\vspace{14pt}

% Centered title, compact 2-line authors, and horizontally flowed affiliations
\begin{center}
  {\LARGE\bfseries NOMUS-preview, A Neural Operator Model \\[3pt] for Universal Simulation\par}
  \vspace{12pt}
  {\normalsize
    Yi Tan$^{1}$, Mingzhi Ye$^{2}$, Yanhui Chen$^{3}$, Elsie Dai$^{4}$, Tongxu Lin$^{5}$, Shaobin Ling$^{6}$, \\[2pt]
    Zhaorong Dai$^{7}$, Weijian Liu$^{8}$, Langqi Zhao$^{1}$, Wenyuan Li$^{9}$, E.~W.$^{10,*}$
  \par}
  \vspace{8pt}
  \begin{minipage}{0.96\textwidth}
    \centering
    \footnotesize\color{black!78}\setlength{\baselineskip}{11.5pt}
    $^{1}$School of Information Engineering, Guangdong University of Technology \quad
    $^{2}$School of Mathematics and Statistics, Guangdong University of Technology \quad
    $^{3}$School of Computer Science and Technology, Guangdong University of Technology \quad
    $^{4}$Peking University \quad
    $^{5}$Beijing University of Posts and Telecommunications \quad
    $^{6}$Chinese University of Hong Kong (Shenzhen) \quad
    $^{7}$Pratt School of Engineering, Duke University, Durham, NC 27708, USA \quad
    $^{8}$College of Semiconductors (National Graduate College for Engineers), Southern University of Science and Technology, Shenzhen, Guangdong 518055, China \quad
    $^{9}$Hokkaido University \quad
    $^{10}$School of Computer Science, Peking University
    \par
  \end{minipage}
\end{center}

\blfootnote{\scriptsize $^{*}$Corresponding author (\texttt{aliiiiezer@gmail.com}). Author contact emails in author order, \texttt{tyyeahhhhh@outlook.com}, \texttt{yemingzhi@mails.gdut.edu.cn}, \texttt{clr367478@gmail.com}, \texttt{elsiedai@outlook.com}, \texttt{tongxu.linjy@gmail.com}, \texttt{ab.pixel.pixel@gmail.com}, \texttt{zhaorong.dai@duke.edu}, \texttt{12640019@mail.sustech.edu.cn}, \texttt{zlqgonnabewealthy6@gmail.com}, \texttt{liwenyuan116@gmail.com}, \texttt{aliiiiezer@gmail.com}. \\ Project resources: interactive comparison website \url{https://tyeah-kaixin.github.io/nomus-preview/} (mirror: \url{https://huggingface.co/spaces/Tyeahx/nomus-preview}); promotional video \url{https://github.com/tyeah-kaixin/nomus-preview/blob/main/assets/nomus-preview-promo.mp4}; project repository \url{https://github.com/tyeah-kaixin/nomus-preview}.}
\vspace{14pt}

% Plain indented Abstract without border or tint (Qwen3 / DeepSeek style)
\begin{center}
  {\normalsize\bfseries Abstract}
\end{center}
\vspace{2pt}
\begin{center}
  \begin{minipage}{0.90\textwidth}
    \small\setlength{\parskip}{0pt}
    Building a universal physical foundation model across fluid dynamics, solid mechanics, materials science, wave propagation, granular flow, plasma physics, and molecular electronic structure remains difficult because physical inputs span heterogeneous spatial representations, dynamical evolution couples multiscale interactions across fields, and strict accuracy constraints compete with computational throughput. We present NOMUS-preview, a universal physical computation framework that combines a unified neural physics foundation model with a multi-path numerical collaboration engine. The neural core contains approximately 3B parameters with a hidden dimension of 2,048 across 24 hybrid layers. Six heterogeneous encoders map distinct input modalities into a unified physical latent space while preserving the original geometry and topology. Four parallel branches comprising multiscale neural operators, spatial attention, selective temporal state space models, and physics coupling modules advance the latent dynamics, followed by multiscale decoders, physics consistency modules, and residual and uncertainty heads that output state predictions together with reliability diagnostics. A two-stage physics-aware router schedules four computation paths covering parameterized response reuse, direct neural inference, residual-driven local numerical refinement, and standalone numerical solving, supported by adaptive time integration and a multi-stream mixed-precision GPU runtime for full FP64 host delivery. We evaluate NOMUS-preview on a single consumer GPU across 11 benchmark families, 98 measured operating points, and a fixed-geometry molecular DFT and SCF extension. Under tight error control or improved accuracy relative to official baselines, NOMUS-preview achieves multi-fold to order-of-magnitude end-to-end speedups across forward simulations, sub-micrometer error convergence and complete decision agreement in inverse design, and matched DFT accuracy against independent strict references. All same-device measurements and cross-device reference results are reported under strictly separated protocols.
  \end{minipage}
\end{center}
\vspace{10pt}

\section{Introduction}
\label{sec:intro}

Constructing a unified simulation framework for diverse physical phenomena remains a central goal in scientific computing and engineering. Across fluid mechanics, solid mechanics, porous media flow, granular dynamics, wave propagation, and planetary dynamics, individual disciplines rely on distinct mathematical formulations and numerical pipelines that span the Navier-Stokes equations, finite element constitutive models, coupled multiphase flow equations, and local particle interactions. Public benchmarks such as PDEBench \citep{takamoto2022pdebench} and The Well \citep{ohana2024thewell} demonstrate wide variation in state variables and spatiotemporal dynamics across PDE families, while LagrangeBench \citep{toshev2023lagrangebench}, PoreML \citep{poreml2026}, and WaveBench \citep{liu2024wavebench} cover particle mechanics, porous media, and wave inversion tasks. Fragmentation across spatial discretizations, governing equations, and solver toolchains continues to impede the development of universal physical foundation models.

Machine learning has introduced operator learning and data-driven solvers as complementary computational paths for physical simulation \citep{lu2021deeponet,kovachki2023neuraloperator}. \citet{li2021fno} apply spectral convolution to parametric PDE solving via FNO, \citet{lu2021deeponet} construct a branch and trunk network grounded in operator approximation theory, and \citet{raissi2019pinn} embed governing equation residuals directly into the training loss via PINNs. Subsequent methods target specialized physical settings. SpectraNet \citep{spectranet2025}, Lola \citep{rozet2025lola}, and the Helmholtz Neural Operator \citep{zou2023helmholtz} address vorticity, periodic Euler flow, and frequency-domain waves, while the Duhamel Neural Operator \citep{duhamel2026no}, DeepOHeat \citep{yu2025deepoheatv1,liu2023deepoheat}, and NeuralMAG \citep{cai2024neuralmag} model material responses, 3D thermal fields, and micromagnetics. Domain-specific architectures also advance porous media flow through MoNo \citep{mono2026}, PANO \citep{pano2026}, and PoreML \citep{poreml2026}, material point and granular dynamics through GIOROM \citep{giorom2026} and TRACE \citep{trace2026}, and photonic and wave inversion through PIC-Flow \citep{picflow2026}, WaveBench \citep{liu2024wavebench}, and RayProNet \citep{cao2024raypronet}. Although these specialized models achieve strong accuracy within narrow regimes, most remain tied to specific equation families and single spatial discretizations.

As model capacity grows, scientific machine learning is moving from single-task surrogates toward cross-domain physical foundation models. \citet{hao2024dpot} and \citet{herde2024poseidon} investigate joint pretraining across multiple PDE families, \citet{wu2024transolver} generalize transformer solvers to unstructured geometries, \citet{mccabe2025walrus} and \citet{hypde2026} scale continuum dynamics prediction on regular grids, and \citet{worldparticle2026} unify fluid, elastic solid, granular, and molecular dynamics as particle evolution through a particle transformer. Concurrently, GeoPINONet \citep{geopinonet2026}, DrivAerML \citep{ashton2024drivaerml}, PowerFlowNet \citep{lin2024powerflownet}, CoilStellaration \citep{coilstellaration2026}, and GyroSwin \citep{paischer2025gyroswin} extend learned simulation to parametric structures, vehicle aerodynamics, AC power flow, stellarator coil design, and high-dimensional plasma turbulence.

Realizing a universal physical foundation model still faces three structural bottlenecks that directly shape our architecture. Existing cross-domain models generally bind to one spatial discretization, such as regular grids or particles alone, and cannot jointly process continuous fields, unstructured meshes, particles, and spectral data without losing underlying geometry and topology (addressed in Section~\ref{sec:method_encoding}). Real physical evolution simultaneously combines local flux exchange, long-range nonlocal propagation, extended temporal memory, and bidirectional multi-field coupling, which neither a single neural operator nor a single attention mechanism captures adequately (addressed in Section~\ref{sec:method_backbone}). High-fidelity simulation also requires strict conservation laws and tight error control; under strong nonlinearity, stiff equations, or OOD parameters, purely neural forward inference lacks deterministic accuracy guarantees, whereas full numerical solving becomes prohibitively slow across repeated parameter sweeps (addressed in Section~\ref{sec:method_decoding} and Section~\ref{sec:method_engine}).

To overcome these bottlenecks, we propose NOMUS-preview, a universal physical computation framework that unites a neural physics foundation model with a multi-path numerical collaboration engine. Within its neural core, NOMUS-preview embeds fields, meshes, and particles into a shared latent space while preserving original geometry and topology, advances multiscale spatiotemporal dynamics and multi-field coupling through a hybrid physics backbone, and pairs state decoding with explicit physics consistency constraints and self-diagnostic error estimation. Within its execution engine, the framework integrates parameterized response reuse, direct neural inference, residual-driven local numerical refinement, and standalone numerical solving inside one scheduling pipeline on a unified GPU runtime, supporting forward simulation, parameter inversion, and inverse design from macroscopic continuum systems to microscopic electronic structure.

This work makes three primary contributions. We design a topology-preserving unified neural physics architecture combining multi-modal encoding and a 24-layer hybrid physics backbone that retains mesh topology and particle adjacency within a uniform feature dimension, integrating neural operators, spatial attention, selective state space models, and physics coupling modules alongside explicit physics consistency constraints and a joint training objective (Sections~\ref{sec:method_encoding} to \ref{sec:method_decoding}). We develop a residual-driven and uncertainty-driven multi-path computation engine that coordinates response reuse, neural inference, local numerical refinement, and standalone numerical solving through a two-stage physics-aware router, adaptive time integration, and a multi-stream mixed-precision GPU runtime to balance throughput and deterministic accuracy (Section~\ref{sec:method_engine}). We conduct a strict-protocol evaluation on a single consumer GPU under full FP64 host delivery across 11 benchmark families and 98 operating points, validating closed-loop geometry stopping-point inversion and 3D thermal layout optimization while extending testing to fixed-geometry molecular DFT and SCF public comparisons and first-principles speed-boundary screening (Section~\ref{sec:experiments}).

\section{Related Work}
\label{sec:related_work}

\subsection{Learning-Based Physical Simulation}

Graph neural networks capture Lagrangian particle interactions through local message passing \citep{choi2024designsafe,sanchezgonzalez2020gns} and extend to unstructured mesh dynamics in MeshGraphNets \citep{pfaff2021meshgraphnets}. Subsequent studies establish SPH fluid benchmarks in LagrangeBench \citep{toshev2023lagrangebench} and introduce learned dynamics models for granular collapse in TRACE \citep{trace2026} and MPM materials in GIOROM \citep{giorom2026}. \citet{worldparticle2026} unify fluid, cloth, and granular dynamics as particle state evolution by coupling local particle encoding with globally compressed interaction tokens.

Beyond particle systems, domain-specific continuum simulators address distinct physical fields and engineering applications, including multiphase porous media flow \citep{mono2026,pano2026,poreml2026}, 3D heat conduction \citep{yu2025deepoheatv1,liu2023deepoheat}, micromagnetic dynamics \citep{cai2024neuralmag}, and photonic and wave propagation inversion \citep{picflow2026,liu2024wavebench,cao2024raypronet}. Because these simulators bind to a single discretization or narrow PDE class, transferring them across representations remains difficult. NOMUS-preview instead ingests continuous fields, unstructured meshes, and particle systems within a unified latent space while preserving underlying topology to interface directly with multi-discretization numerical solvers (Section~\ref{sec:method_encoding}).

\subsection{Neural Operators and Physics Foundation Models}

Neural operators achieve discretization-independent solving by learning maps between infinite-dimensional function spaces \citep{li2021fno,lu2021deeponet,kovachki2023neuraloperator}. Operator designs have expanded to material dynamic responses in the Duhamel Neural Operator \citep{duhamel2026no}, porous Darcy flow \citep{mono2026,pano2026}, frequency-domain wavefields in the Helmholtz Neural Operator \citep{zou2023helmholtz}, and vorticity and periodic Euler flow in SpectraNet \citep{spectranet2025} and Lola \citep{rozet2025lola}. Alongside pure operator learning, \citet{raissi2019pinn} embed PDE residuals directly into neural optimization, while \citet{um2020solver} and \citet{kochkov2021cfd} couple neural predictors with iterative numerical solvers to correct coarse errors.

Recent work explores cross-task transfer via large-scale pretraining, spanning multi-PDE pretraining in DPOT \citep{hao2024dpot} and Poseidon \citep{herde2024poseidon}, physics-attention solvers for general geometries in Transolver \citep{wu2024transolver}, continuum foundation models in Walrus \citep{mccabe2025walrus} and HyPDE \citep{hypde2026}, and unified particle foundation models in WorldParticle \citep{worldparticle2026}. Existing foundation models typically rely on a single operator structure or pure forward neural inference, which constrains cross-representation compatibility and leaves strict error bounds unverified. NOMUS-preview addresses these limitations through a four-branch hybrid physics backbone (Section~\ref{sec:method_backbone}), explicit physics consistency modules (Section~\ref{sec:method_decoding}), and a residual-driven neural-numerical collaboration engine (Section~\ref{sec:method_engine}).

\subsection{Multi-Domain Simulation Benchmarks and Evaluation}

General PDE suites such as PDEBench \citep{takamoto2022pdebench} and The Well \citep{ohana2024thewell} cover broad families of partial differential equations and spatiotemporal dynamics. Specialized suites further evaluate particle fluids \citep{toshev2023lagrangebench}, porous media \citep{poreml2026}, wave inverse problems \citep{liu2024wavebench}, real-world measured physical systems \citep{hu2026realpdebench}, and 3D external vehicle aerodynamics \citep{ashton2024drivaerml}. Prior studies often measure offline prediction error or single-step inference throughput on data-center GPUs. Extending this evaluation methodology, NOMUS-preview reports worst-frame high-precision error alongside complete FP64 host-delivery latency on a single consumer GPU, assessing cross-domain accuracy and end-to-end efficiency under one consistent standard (Section~\ref{sec:exp_setup} and Appendix~\ref{app:protocol}).

\section{Method}
\label{sec:method}

\subsection{Overall Architecture and Execution Paradigm}
\label{sec:method_overview}

Physical simulation aims to predict the temporal evolution or engineering response of a system given its geometry, initial state, and governing laws. NOMUS-preview represents cross-domain simulation requests as a seven-tuple $\mathcal{X} = (G, S_0, B, M, F, E, T)$ encoding geometric topology, initial physical state, boundary conditions, material properties, external forcing, governing equations, and temporal metadata. From $\mathcal{X}$, the framework produces target physical fields or trajectories together with equation residuals and uncertainty estimates.

\begin{figure}[t!]
  \centering
  \includegraphics[width=0.98\textwidth]{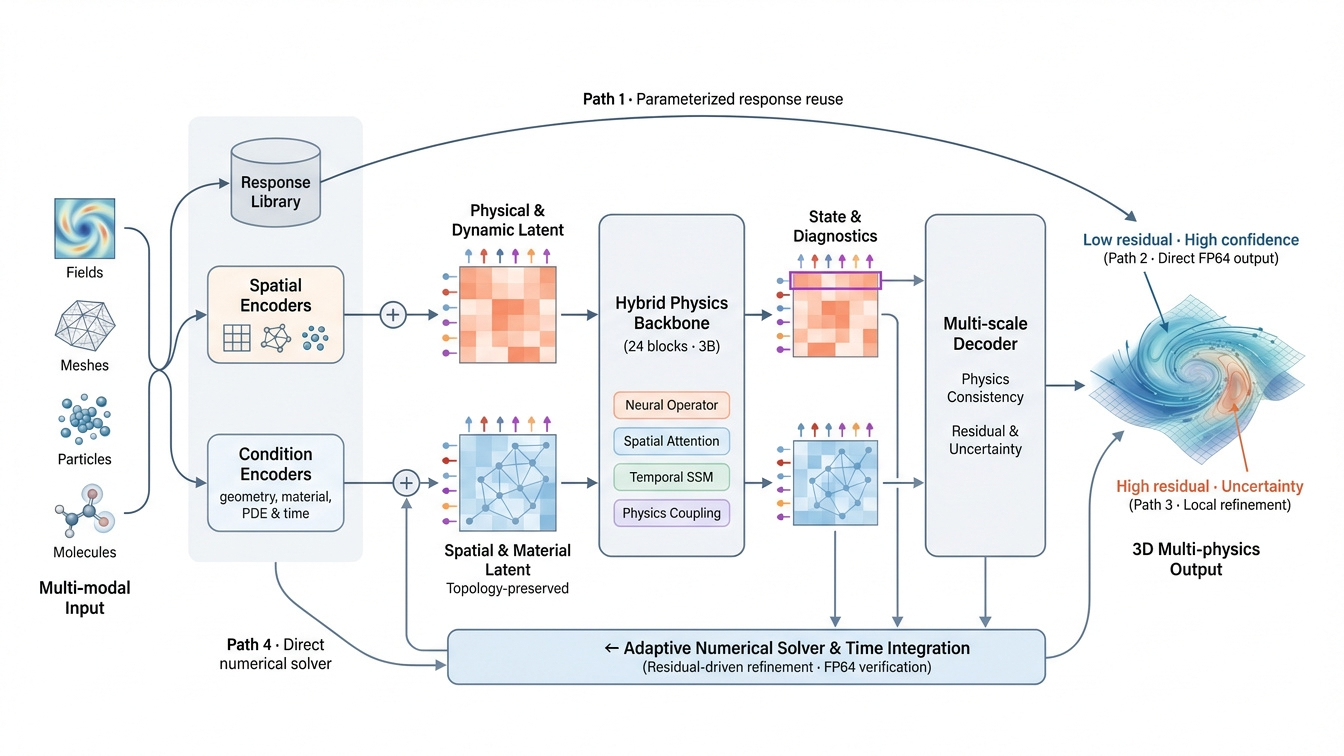}
  \caption{Overall neural-numerical collaborative architecture and two-stage execution loop of NOMUS-preview. Given a seven-tuple physical request and error tolerance $\varepsilon$, the physics-aware router performs pre-execution dispatch across Path 1 response reuse, Path 4 direct numerical solving, and the unified neural physics core. After neural evaluation, post-execution routing examines equation residuals and predictive uncertainty to select Path 2 direct neural delivery or Path 3 local numerical refinement, completing conservation verification and full FP64 host delivery on a mixed-precision GPU runtime.}
  \label{fig:arch}
\end{figure}

To address spatial heterogeneity, multiscale multi-field coupling, and strict accuracy requirements jointly, NOMUS-preview couples a unified neural physics core with a unified physical computation engine (Figure~\ref{fig:arch}). The neural core contains approximately 3B parameters with a hidden dimension of 2,048 across 24 hybrid layers. Multi-modal inputs first map into a topology-preserving unified latent space, evolve through parallel spatial attention, multiscale neural operators, temporal state space models, and physics coupling modules, and pass through multiscale decoders and physics consistency modules to yield predicted states and error diagnostics. The computation engine coordinates parameterized response reuse, direct neural inference, neural-numerical local refinement, and standalone numerical solving under adaptive time integration and a unified GPU runtime.

Processing a single physical request follows a two-stage closed execution loop (Figure~\ref{fig:arch}). Upon receiving request metadata $R = (G, S_0, B, M, F, E, \varepsilon)$ with target error tolerance $\varepsilon$, the physics-aware router executes pre-execution dispatch. Queries matching verified historical assets enter parameterized response reuse directly, whereas strongly stiff or exact-solver tasks route straight to the numerical solver engine. All remaining requests enter the neural core, progressing through heterogeneous encoding and unified latent fusion (Section~\ref{sec:method_encoding}), the 24-layer hybrid physics backbone (Section~\ref{sec:method_backbone}), and multiscale decoding with physics consistency checking (Section~\ref{sec:method_decoding}) to produce state predictions, equation residuals, and predictive uncertainty. Post-execution routing then evaluates these diagnostics. Predictions meeting both tolerance and physical constraints return directly via neural inference; predictions exhibiting large local residuals or excessive uncertainty escalate to the neural-numerical path, where the predicted field initializes error-region localization and targeted numerical refinement under adaptive time integration prior to conservation verification and FP64 host delivery (Section~\ref{sec:method_engine}).

\subsection{Heterogeneous Encoding and Unified Latent Representation}
\label{sec:method_encoding}

Cross-domain physical simulation confronts severe input heterogeneity. Eulerian fluids and thermal fields live on regular grids, solid mechanics operates on unstructured finite element meshes, granular and large-deformation media evolve as Lagrangian particles, and all dynamics depend on 3D boundaries, constitutive material parameters, and governing equations. Flattening heterogeneous inputs directly into plain sequences discards geometric topology and spatial adjacency. NOMUS-preview avoids this loss through a three-stage pipeline of modality-specific encoding, unified dimension projection, and structured latent fusion.

Modality-specific encoders form two functional groups covering spatial states and physical conditions. Spatial state encoders match native domain discretizations. The Field Encoder processes regular grids and continuous multivariable fields through patch embedding, convolutional feature extraction, channel projection, and spatial coordinate encoding. The Mesh Encoder applies graph mesh message passing \citep{pfaff2021meshgraphnets} to aggregate features across unstructured mesh nodes and element adjacencies. The Particle Encoder follows local particle interaction modeling \citep{worldparticle2026,sanchezgonzalez2020gns} via spatial neighbor search and local interaction encoding. Physical condition encoders map structural constraints into structured tokens. The Geometry Encoder extracts representations from 3D CAD surfaces, surface normals, curvature, and spatial distances; the Material Encoder embeds density, elastic modulus, viscosity, and nonlinear constitutive parameters; and the Condition Encoder encodes initial and boundary conditions, external forcing, governing equations, and temporal metadata.

Dedicated projection layers $P_i$ align every modality into a shared 2,048-dimensional latent space according to
\begin{equation}
Z_i = P_i(X_i) + E_{\mathrm{pos}} + E_{\mathrm{type}} + E_{\mathrm{cond}}, \qquad Z \in \mathbb{R}^{N \times 2048},
\label{eq:latent_proj}
\end{equation}
where $E_{\mathrm{pos}}$, $E_{\mathrm{type}}$, and $E_{\mathrm{cond}}$ encode spatial coordinates, physical data type, and physical conditioning. Equation~\eqref{eq:latent_proj} unifies only the feature dimension entering the backbone while retaining original mesh topology, particle adjacency lists, and spatial coordinate indices in the underlying data structures. Retaining these native structures enables uniform cross-modal tensor computation inside the backbone while permitting direct invocation of geometry-matched spatial operators.

After dimension alignment, latent representations partition semantically into four components. The Spatial Latent $Z_s$ encodes geometry and neighborhood structure, the Physical Latent $Z_p$ captures instantaneous physical field states, the Material Latent $Z_m$ represents constitutive material behavior, and the Dynamic Latent $Z_d$ summarizes historical evolution trends. Cross-attention, conditional modulation, gated residual fusion, and multiscale aggregation combine these four components into the unified backbone input $Z_{\mathrm{unified}} = \operatorname{Fusion}(Z_s, Z_p, Z_m, Z_d)$.

\subsection{Multi-Scale Hybrid Physics Backbone}
\label{sec:method_backbone}

\begin{figure}[t!]
  \centering
  \includegraphics[width=0.98\textwidth]{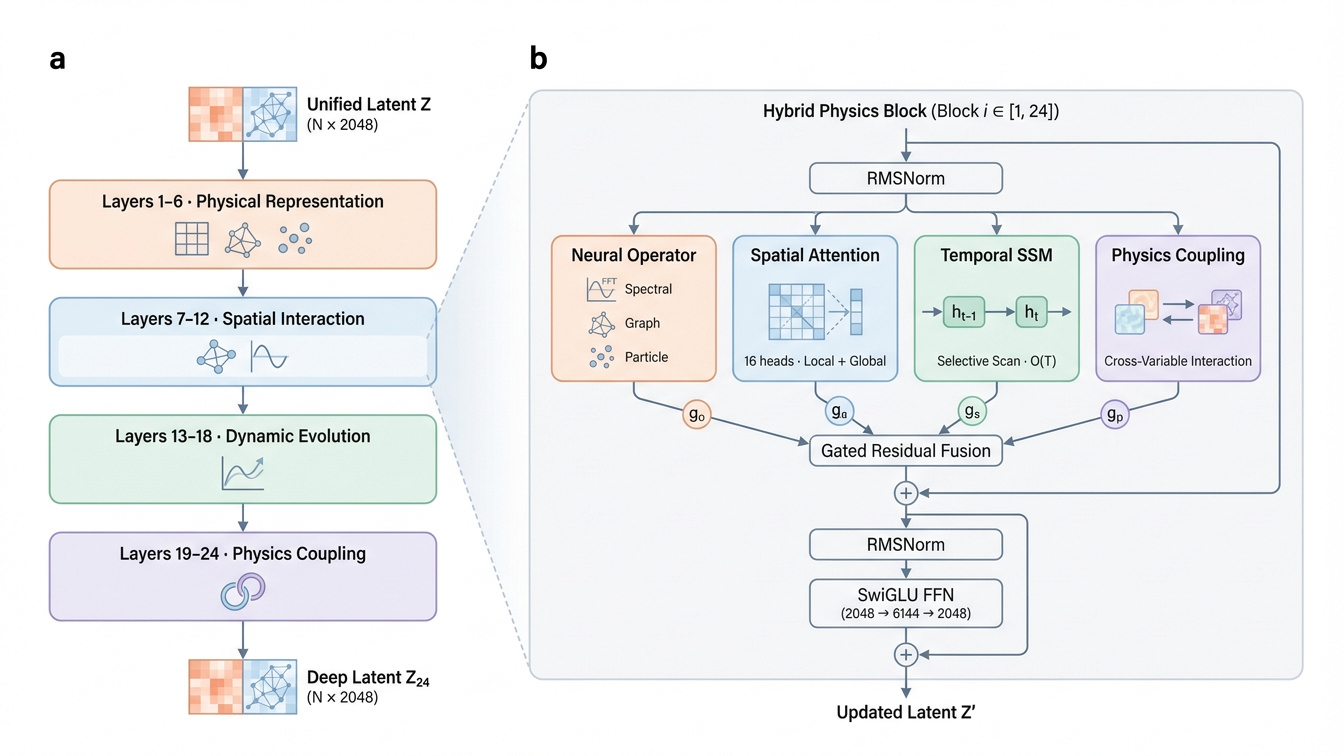}
  \caption{Depth-wise organization of the 24-layer hybrid physics backbone and internal structure of a single Hybrid Physics Block. Panel a compares the four progressive functional stages across Layers 1 to 24 from unified latent input $Z$ to deep latent representation $Z_{24}$. Panel b shows the four parallel branches inside each block, combined via dynamic gated weights $g_o, g_a, g_s, g_p$ and residual connections before the SwiGLU feed-forward update.}
  \label{fig:backbone}
\end{figure}

Within the unified latent space $Z_{\mathrm{unified}} \in \mathbb{R}^{N \times 2048}$, the backbone must jointly model discretization-matched multiscale operators, nonlocal global spatial interactions, long-horizon temporal memory, and bidirectional multi-field coupling. NOMUS-preview stacks 24 homogeneous Hybrid Physics Blocks with a hidden dimension of 2,048 and RMSNorm normalization (Figure~\ref{fig:backbone}). Every block executes four parallel branches covering Neural Operator, Spatial Attention, Temporal SSM, and Physics Coupling, followed by gated residual fusion and a SwiGLU feed-forward update.

The Neural Operator branch adopts the kernel integral formulation \citep{kovachki2023neuraloperator} to preserve multiscale discretization adaptability, written as
\begin{equation}
(\mathcal{K}_a u)(x) = \int_D \kappa_\theta\big(x, y, a(x), a(y)\big)\,u(y)\,dy.
\label{eq:kernel_op}
\end{equation}
Using the geometric structures preserved in Section~\ref{sec:method_encoding}, this branch dispatches to three discretization-matched realizations. Regular grids and periodic domains run a Spectral Operator inspired by FNO \citep{li2021fno} that evaluates $\mathcal{K}_\theta(u) = \mathcal{F}^{-1}(R_\theta \cdot \mathcal{F}(u))$ in frequency space to capture smooth global modes. Unstructured meshes run a Graph Operator \citep{pfaff2021meshgraphnets} for message passing and kernel integration along topological edges. Particle systems run a Particle Operator \citep{sanchezgonzalez2020gns} that aggregates local states through spatial neighbor search and local kernel interactions.

Spatial operators alone do not cover all spatiotemporal propagation regimes. Graph and particle operators focus on local neighborhoods and transmit long-range waves or global pressure constraints slowly; spectral operators require regular grids; and spatial operators do not maintain long-term temporal memory. Each block therefore runs parallel Spatial Attention and Temporal SSM branches. Spatial Attention uses 16-head multi-head attention \citep{vaswani2017attention} with a per-head dimension of 128, continuous coordinate embeddings, and multiscale attention to capture arbitrary nonlocal dependencies. On large spatial domains, this branch applies compressed latent interaction \citep{wu2024transolver,worldparticle2026}, combining local neighborhood attention with compressed global latent tokens to maintain tractable complexity while enabling global propagation. The Temporal SSM branch models long-horizon evolution via an input-dependent selective state space model \citep{gu2024mamba}, expressed as
\begin{equation}
h_t = \bar{A}_t h_{t-1} + \bar{B}_t x_t, \qquad y_t = C_t h_t + D x_t.
\label{eq:ssm}
\end{equation}
Through state projection, selective parameter generation, and selective scanning, the Temporal SSM branch adapts memory decay and input injection to the current state, capturing multi-step trajectories and multiple temporal scales with linear sequence complexity.

Strongly coupled physical systems require explicit cross-variable interaction across fluid velocity, pressure, and density, solid displacement, strain, and stress, thermal temperature, heat flux, and heat sources, electromagnetic fields and currents, porous pressure, seepage, and porosity, and plasma density, velocity, and electromagnetic fields. The Physics Coupling branch establishes cross-variable exchange in latent space using cross-variable attention, physical condition projection, and gated interactions to enforce mutual consistency across evolving fields.

Because physical systems place different weights on these four mechanisms, each block aggregates branch outputs via gated residual fusion, defined by
\begin{equation}
Z' = Z + g_a A(Z) + g_o O(Z) + g_s S(Z) + g_p P(Z),
\label{eq:gated_fusion}
\end{equation}
where $A(Z)$, $O(Z)$, $S(Z)$, and $P(Z)$ denote the outputs of Spatial Attention, Neural Operator, Temporal SSM, and Physics Coupling, and $g_a, g_o, g_s, g_p$ are dynamic gating weights. A SwiGLU feed-forward network $\operatorname{SwiGLU}(Z) = W_2[\operatorname{Swish}(W_1 Z) \odot W_3 Z]$ with an intermediate width of 6,144 then performs nonlinear channel mixing back to dimension 2,048. Across the 24-layer stack, every layer preserves the identical Hybrid Physics Block structure while progressing through four functional stages from physical representation in Layers 1 to 6, spatial interaction in Layers 7 to 12, and dynamic evolution in Layers 13 to 18 to physics coupling and output integration in Layers 19 to 24, yielding the deep latent representation $Z_{24} \in \mathbb{R}^{N \times 2048}$.

\subsection{Multi-Scale Decoding, Physics Consistency, and Training Objective}
\label{sec:method_decoding}

After 24 layers of latent evolution, $Z_{24} \in \mathbb{R}^{N \times 2048}$ must decode back into task-matched physical structures while satisfying conservation laws and producing reliability diagnostics for downstream routing.

The Multi-scale Physics Decoder routes $Z_{24}$ to five specialized decoding heads. The Field Decoder reconstructs continuous fields via pointwise projection and multiscale upsampling. The Mesh Decoder recovers nodal and elemental variables, interface fluxes, local gradients, and stress-strain tensors. The Particle Decoder outputs particle states $P_i = (x_i, v_i, m_i, \rho_i, F_i)$. The Spectral Decoder predicts spectral coefficients and applies inverse transforms to physical space. The Dynamics Decoder predicts either the next state $\hat{S}_{t+\Delta t}$ or the time derivative $\widehat{dS/dt}$ for trajectory rollout.

To curb conservation drift and non-physical outputs from purely data-driven decoding, five Physics Consistency modules constrain decoded states. The Conservation Module evaluates conserved variables and shared interface fluxes under $\frac{\partial U}{\partial t} + \nabla \cdot F(U) = S$ to maintain mass, momentum, energy, and charge balance. The Constitutive Module maps strain, strain rate, temperature, material parameters, and historical internal variables to stress, tangent stiffness, and energy density across elastoplastic and nonlinear material behaviors. The Hamiltonian and Symplectic Module follows Hamiltonian neural networks \citep{greydanus2019hnn} to enforce canonical structure $\dot{q} = \frac{\partial H}{\partial p}$ and $\dot{p} = -\frac{\partial H}{\partial q}$ on conservative mechanical and planetary systems. The Dissipation Module imposes directional dissipation and entropy production constraints on viscous, thermal, frictional, and irreversible processes. The Residual Correction module follows physics-informed residual evaluation \citep{raissi2019pinn} to compute governing equation residuals $r = \frac{\partial \hat{u}}{\partial t} - \mathcal{N}(\hat{u}; \mu)$ and quantify local physical violations.

Under strong stiffness, singular gradients, or OOD conditions, parallel Residual and Uncertainty heads provide self-diagnostic outputs. The Residual Head predicts the spatial residual distribution to pinpoint high-error zones, while the Uncertainty Head outputs a Gaussian predictive distribution $p(u \mid x) = \mathcal{N}(\mu_\theta(x), \sigma_\theta^2(x))$ quantifying predictive mean and variance for the post-execution router in Section~\ref{sec:method_engine}.

Network parameters are trained end-to-end on a unified corpus $\mathcal{D} = (G, S_0, B, M, F, E, S_{1:T})$ aggregating high-fidelity simulations, physical experiments, and public scientific datasets under a seven-term weighted joint objective, given by
\begin{equation}
\begin{aligned}
\mathcal{L} &= \lambda_1 \mathcal{L}_{\mathrm{field}} + \lambda_2 \mathcal{L}_{\mathrm{rollout}} + \lambda_3 \mathcal{L}_{\mathrm{PDE}} + \lambda_4 \mathcal{L}_{\mathrm{conservation}} \\
&\quad + \lambda_5 \mathcal{L}_{\mathrm{boundary}} + \lambda_6 \mathcal{L}_{\mathrm{constitutive}} + \lambda_7 \mathcal{L}_{\mathrm{uncertainty}}.
\end{aligned}
\label{eq:joint_loss}
\end{equation}
In Equation~\eqref{eq:joint_loss}, $\mathcal{L}_{\mathrm{field}}$ and $\mathcal{L}_{\mathrm{rollout}}$ supervise single-step accuracy and multi-step stability, the middle four terms enforce PDE residuals, conservation laws, boundary conditions, and constitutive constraints, and $\mathcal{L}_{\mathrm{uncertainty}}$ calibrates predictive uncertainty. Training proceeds through five progressive stages spanning unified physical representation pretraining, cross-domain dynamics pretraining, multi-physics joint training, long-horizon rollout training, and inverse-design training.

\subsection{Unified Computation Engine and Adaptive Numerical Runtime}
\label{sec:method_engine}

Scientific and engineering workloads mix repetitive parameter sweeps over similar geometries with stiff, high-precision tasks requiring deterministic numerical guarantees. Surrounding the neural core, NOMUS-preview implements a Unified Physical Computation Engine organizing Path 1 Response Reuse, Path 2 Neural Inference, Path 3 Neural plus Solver, and Path 4 Numerical Solver along a continuous efficiency-accuracy spectrum. Using request metadata $R = (G, S_0, B, M, F, E, \varepsilon)$, the physics-aware router runs two-stage dispatch, directing reusable queries to Path 1 and stiff or exact-solver workloads to Path 4 before neural execution, and selecting Path 2 delivery or escalation to Path 3 or Path 4 after neural execution based on residuals and uncertainty.

The Path 1 Parameterized Response Engine abstracts verified historical solutions as $\mathcal{R} = \Phi(G,\allowbreak S_0,\allowbreak B,\allowbreak M,\allowbreak F,\allowbreak E,\allowbreak \Theta)$, where $\Theta$ denotes solver configuration, and controls reuse accuracy via parameter fingerprinting and three-stage admission. Structural Matching verifies equation, geometry, mesh, and boundary compatibility; Parameter Matching checks material, initial-state, and forcing ranges; and Accuracy Validation checks applicability, residuals, and physical constraints. Approved requests execute full-response reuse, intermediate-artifact reuse covering matrix factorizations, preconditioners, spectral coefficients, frozen atomic-orbital quadrature grids, and quantum Hamiltonian spectral bases, local incremental updates, or multi-step state reuse such as electronic state reuse within nuclear displacement thresholds.

Unmatched queries satisfying tolerance $\varepsilon$ exit directly through Path 2. Queries with elevated residuals or uncertainty invoke Path 3 following neural-numerical collaboration principles \citep{um2020solver,kochkov2021cfd}. Path 3 takes the neural prediction as an initial field, computes PDE residuals, localizes high-error regions, runs targeted numerical refinement, and verifies conservation and accuracy before delivery. Extreme stiffness or severe OOD regimes fall back directly to Path 4 standalone numerical solving. The embedded Numerical Solver Engine supports multiple solver classes. Spatial discretizations cover FDM, FVM, FEM, high-order Q8 elements, SPH, and MPM; sparse linear solvers cover CG, PCG, GMRES, LU, Cholesky, AMG, and Multigrid; nonlinear solvers include Newton, Newton-Krylov, and Jacobian-vector products; spectral and open-quantum solvers cover FFT, IFFT, and Bohr-frequency block propagation; and electronic structure solving covers fixed-geometry Kohn-Sham DFT and SCF with streamed density fitting and adjacent-geometry occupied-orbital projection warm starts.

Temporal evolution problems take the unified form $\frac{dS}{dt} = F_\theta(S, t, \mu)$ and pair with Adaptive Time Integration matched to stiffness and conservation properties. Non-stiff high-accuracy tasks select DOPRI5 \citep{dormand1980dopri5} and higher-order DOP853, mixed-stiffness dynamics select LSODA \citep{petzold1983lsoda}, strongly dissipative and stiff systems select Implicit Euler and BDF, and conservative Hamiltonian systems select symplectic integrators. Under DOPRI5, the embedded solution difference $e_n = y_{n+1}^{(5)} - y_{n+1}^{(4)}$ defines the normalized error and step-size update
\begin{equation}
E = \sqrt{\frac{1}{N}\sum_{i=1}^{N}\left(\frac{e_i}{\mathrm{atol}_i + \mathrm{rtol}_i \max(|S_i^n|, |S_i^{n+1}|)}\right)^2},
\label{eq:step_err}
\end{equation}
\begin{equation}
h_{\mathrm{new}} = h \cdot \operatorname{clip}\!\left(f_{\min}, f_{\max}, s E^{-1/5}\right).
\label{eq:step_size}
\end{equation}
The integrator accepts steps satisfying $E \le 1$, rejects and recomputes steps with $E > 1$, switches to implicit schemes when stiffness increases, and verifies conservation laws, physical bounds, PDE residuals, and boundary conditions throughout integration.

\begin{figure}[t!]
  \centering
  \includegraphics[width=0.98\textwidth]{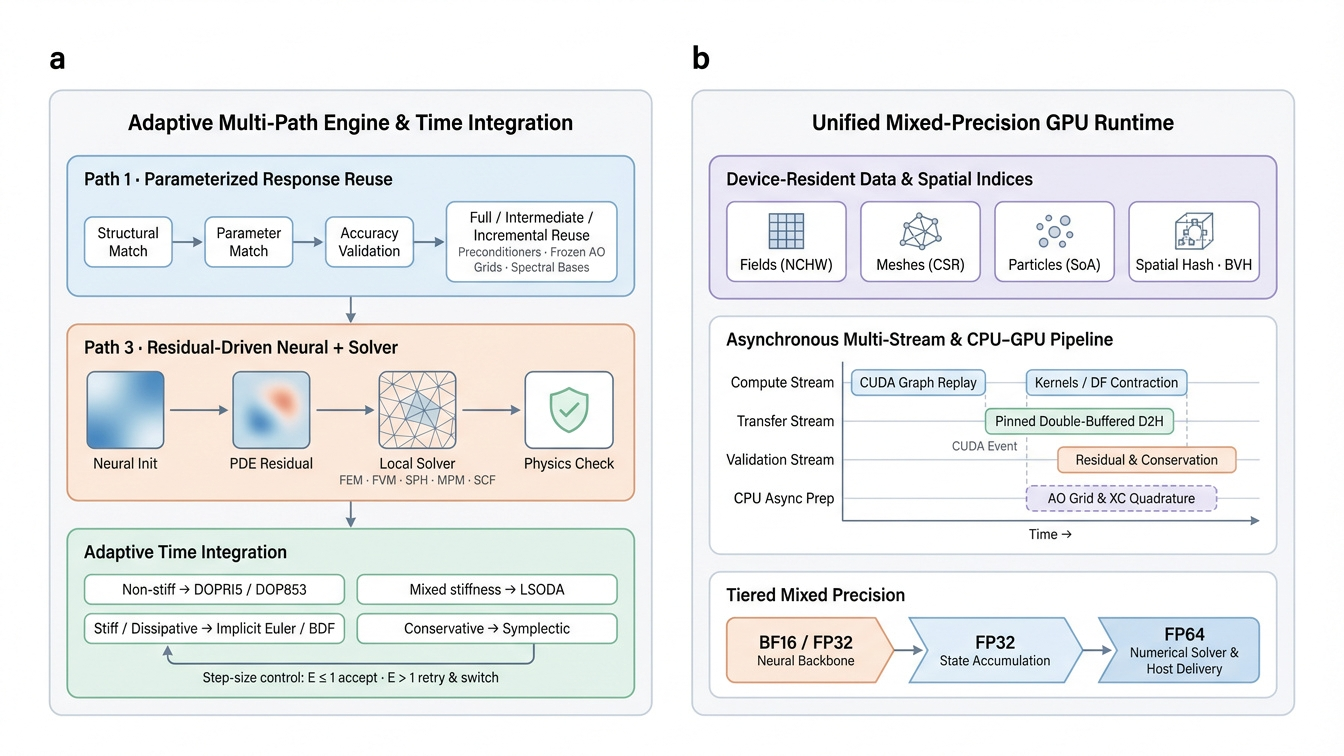}
  \caption{Unified physical computation engine and mixed-precision GPU runtime of NOMUS-preview. Panel a shows the adaptive multi-path engine and time integration pipeline, covering three-stage Path 1 response admission, residual-localized Path 3 multi-discretization refinement, and stiffness-aware integrator selection with error-controlled step sizing. Panel b presents device-resident data and spatial index layouts, asynchronous overlap across three CUDA streams and CPU preparation, and tiered mixed-precision promotion from BF16 and FP32 to FP64.}
  \label{fig:engine}
\end{figure}

All computation paths run on a unified GPU runtime that avoids redundant host-device copies between neural and numerical stages (Figure~\ref{fig:engine}). Model weights, NCHW and NDHWC regular fields, CSR unstructured meshes, SoA particle arrays, cached buffers, and sparse spatial indices comprising uniform grids, spatial hashes, cell-linked lists, bounding volume hierarchies, active masks, and compact indices remain resident on the GPU. Scheduling overlaps computation, memory transfer, and verification across Compute, double-buffered pinned Transfer, and Validation CUDA streams coordinated via CUDA events and CUDA Graph replay, while asynchronously pipelining CPU quadrature and exchange-correlation evaluation with GPU density-fitting contractions on molecular workloads. Tiered mixed precision runs the neural backbone in BF16 and FP32, accumulates states in FP32, and promotes directly into FP64 for sensitive numerical solvers, residual checking, and full host delivery (Appendix~\ref{app:runtime}).

\section{Experiments}
\label{sec:experiments}

\subsection{Experimental Setup and Evaluation Protocol}
\label{sec:exp_setup}

We evaluate NOMUS-preview on a benchmark suite spanning 11 physical evaluation families, 98 measured operating points, and 33 reference publications across all four spatial representations introduced in Section~\ref{sec:method_encoding}. Eulerian regular fields and continuous PDE benchmarks cover PDEBench \citep{takamoto2022pdebench}, The Well \citep{ohana2024thewell}, PlanetSWE \citep{mccabe2025walrus,hypde2026}, FerroX \citep{duhamel2026no}, NeuralMAG \citep{cai2024neuralmag}, and DeepOHeat-v1 \citep{yu2025deepoheatv1,liu2023deepoheat}. Unstructured and multiphase porous meshes cover PoreML \citep{poreml2026}, MoNo \citep{mono2026}, PANO \citep{pano2026}, AgentFEM \citep{agentfem2025bracket}, GeoPINONet \citep{geopinonet2026}, and AC power flow \citep{lin2024powerflownet}. Lagrangian particles and granular media cover WorldParticle \citep{worldparticle2026,worldparticle2026inv}, LagrangeBench \citep{toshev2023lagrangebench}, TRACE \citep{trace2026}, GIOROM \citep{giorom2026}, and DesignSafe \citep{choi2024designsafe}. Spectral waves and high-dimensional plasma turbulence cover WaveBench \citep{liu2024wavebench}, PIC-Flow \citep{picflow2026}, Overthrust \citep{zou2023helmholtz}, and GKW R239 \citep{paischer2025gyroswin}. To test microscopic electronic structure, we add 100 fixed-geometry 12-heavy-atom QM40 molecules for DFT and SCF against public SAIL timings \citep{sail2026}, together with same-theory Born-Oppenheimer molecular dynamics speed-boundary screening against OrbMol-v2 \citep{orbital2025orbmol}. All primary matched comparisons run on a single NVIDIA RTX 5060 GPU.

End-to-end timing follows a full-request latency protocol measured from request arrival until complete FP64 physical fields or trajectories reside in host memory, including file synchronization and hash verification where required. One-time setup costs covering model loading, response library precomputation, and CUDA Graph capture are recorded separately from warm request latency. Accuracy assessment reports frame-level relative $L_2$ error $\epsilon_{\mathrm{rel}}^{(t)} = \|\hat{u}^{(t)} - u^{(t)}\|_2 / \|u^{(t)}\|_2$, VRMSE, nRMSE, MAE, and trajectory MSE, focusing on worst-frame rollout error and direct baseline comparison. Because prior studies often report data-center GPU step throughput rather than complete request latency, we rerun official baseline checkpoints on the identical RTX 5060 in alternating forward and reverse timing order and separate same-GPU neural baselines, same-GPU numerical baselines, and cross-device references. No GPU-versus-CPU speedup ratios appear in the main comparison table; full protocol details and the complete family breakdown appear in Appendix~\ref{app:protocol} and Appendix~\ref{app:families}.

\subsection{Cross-Domain and Multi-Representation Main Results}
\label{sec:exp_main}

Table~\ref{tab:main_results} summarizes 18 representative same-GPU operating points ordered by ascending minimum speedup, comprising 17 same-GPU neural baselines and one same-GPU numerical baseline (K01), while Figure~\ref{fig:scatter} shows the global measured distribution across all operating points. Under complete FP64 host delivery, NOMUS-preview holds worst-frame relative $L_2$ error between $10^{-8}$ and $10^{-5}$ across large-scale benchmarks while achieving end-to-end speedups from $1.12\times$ to $1{,}644\times$ depending on memory bandwidth and path composition.

\begin{table}[tbp]
  \centering
  \caption{Representative main experimental results under single-GPU (NVIDIA RTX 5060) complete FP64 host delivery, ordered by ascending minimum speedup. Every baseline method includes its corresponding publication reference, and no CPU-versus-GPU ratios are included.}
  \label{tab:main_results}
  \scriptsize
  \renewcommand{\arraystretch}{1.08}
  \setlength{\tabcolsep}{3.4pt}
  \begin{tabularx}{\textwidth}{@{}r l >{\raggedright\arraybackslash}p{3.0cm} >{\raggedright\arraybackslash}p{2.5cm} >{\raggedright\arraybackslash}p{1.2cm} >{\raggedright\arraybackslash}X r r r@{}}
    \toprule
    \# & ID & Task and Scale & Baseline Method & Scope & Accuracy and Quality Result & Ours (s) & Ref (s) & Speedup \\
    \midrule
    1  & M02 & NeuralMAG bilayer, $1024^2\times 2$, 200 frames, 5.03 GB/case & FP16 U-Net \citep{cai2024neuralmag} & Same GPU & Worst rel. $L_2$ $1.62\times 10^{-7}$ & 9.39--9.56 & 10.68--10.85 & $1.12\times$ \\
    2  & E03 & WaveBench final-state inversion, 500 cases, $128^2$ & FNO-4 \citep{liu2024wavebench} & Same GPU & 495/500 lower, rel. $L_2$ 22.68\% vs 36.49\% & 0.785 & 1.06 & $1.35\times$ \\
    3  & K01 & GKW R239 five-window plasma, 894.77 MB & Fused DOPRI5 \citep{dormand1980dopri5,paischer2025gyroswin} & Same GPU num. & Worst rel. $L_2$ $7.25\times 10^{-5}$ vs DOP853 & 53.73 & 77.83 & $1.45\times$ \\
    4  & L01 & LagrangeBench Taylor-Green, 8,000 particles, 55 frames & GNS \citep{toshev2023lagrangebench,sanchezgonzalez2020gns} & Same GPU & 165-frame worst rel. $L_2$ $7.98\times 10^{-5}$ & 2.911--2.925 & 4.599--4.65 & $1.58\times$ \\
    5  & T05 & Gray-Scott reaction-diffusion, 26 holdouts, $128^2$ & Released FNO \citep{ohana2024thewell,li2021fno} & Same GPU & 2,736-frame worst rel. $L_2$ $4.30\times 10^{-7}$ & 0.549--0.615 & 1.324--1.887 & 2.38--$3.07\times$ \\
    6  & F01 & PDEBench circular dam break, 200 cases, $128^2$, 18,200 frames & Official FNO \citep{takamoto2022pdebench,li2021fno} & Same GPU & Worst rel. $L_2$ $2.34\times 10^{-8}$ & 1.49--1.498 & 4.016--4.098 & 2.70--$3.66\times$ \\
    7  & R02 & PoreML 3D displacement, $256^3$, 3 cases, 42.95 GB/case & UNet3D FP16 \citep{poreml2026} & Same host & Phase, pressure, velocity MAE $-$7.7\% to $-$67.5\% & 15.59--17.17 & 81.40--97.03 & 4.74--$6.19\times$ \\
    8  & W01 & WorldParticle 3D dam break, 20 cases $\times$ 599 frames, 7,020 ptcl. & WorldParticle BF16 \citep{worldparticle2026} & Same GPU & 20/20 lower position and velocity MSE & 30.9--34.86 & 181.7--192.1 & 5.51--$5.89\times$ \\
    9  & M01 & FerroX thin film, 4 cases $\times$ 400 frames, 1,600 frames & Duhamel-NO \citep{duhamel2026no} & Same GPU & Worst rel. $L_2$ $1.70\times 10^{-7}$ & 0.15--0.21 & 1.658--1.701 & 7.88--$11.36\times$ \\
    10 & F03 & PDEBench 1D reaction-diffusion, 1,000 cases, 1,024 pts & Official FNO \citep{takamoto2022pdebench,li2021fno} & Same GPU & Mean nRMSE 0.0057 vs 0.3157, 995/1,000 lower & 0.392 & 3.257 & $8.31\times$ \\
    11 & T14 & Periodic multi-quadrant Euler, $512^2$, 97 frames $\times$ 5 fields & Released FNO \citep{ohana2024thewell,li2021fno} & Same GPU & Mean VRMSE reduced by 69.9\% and 94.9\% & 0.711--0.842 & 7.099--7.204 & 8.52--$9.77\times$ \\
    12 & G03 & MPM-Verse plasticine, 73,441 and 47,246 ptcl., 194 frames & GIOROM \citep{giorom2026} & Same GPU & Rel. error 0.78\% and 0.05\% vs 5.60\% and 6.44\% & 0.378--0.998 & 8.878--13.412 & 8.89--$27.28\times$ \\
    13 & W06 & Deep Lagrangian, 4,096 particles, 800 steps & WorldParticle BF16 \citep{worldparticle2026} & Same GPU & Position MSE $-$8.69\%, velocity MSE $-$12.94\% & 8.64 & 96.77 & $11.20\times$ \\
    14 & W07 & Deep Lagrangian, 14,550 particles, 800 steps & WorldParticle BF16 \citep{worldparticle2026} & Same GPU & Position MSE $-$5.88\%, velocity MSE $-$12.81\% & 64.20 & 778.2 & $12.12\times$ \\
    15 & F02 & PDEBench diffusion-sorption, 1,000 cases, warm batch & Official FNO \citep{takamoto2022pdebench,li2021fno} & Same GPU & Worst rel. $L_2$ $5.60\times 10^{-6}$ vs LSODA & 0.279 & 4.375 & $15.68\times$ \\
    16 & G01 & Sand-3D granular collapse, 11k and 20k ptcl., 349 frames & TRACE \citep{trace2026} & Same GPU & Rel. $L_2$ 9.52\% and 13.32\% vs 13.63\% and 16.51\% & 0.552--0.802 & 97.08--275.0 & 172--$345\times$ \\
    17 & T02 & Random-inclusion acoustics, $256^2$, 96 frames $\times$ 3 fields & Walrus FP32 \citep{mccabe2025walrus} & Same GPU & Worst rel. $L_2$ $8.90\times 10^{-5}$ across 864 frames & 0.129--0.224 & 176--190.4 & 591--$1{,}088\times$ \\
    18 & P01 & PlanetSWE long horizon, $256\times 512$, 1,002 fr., 3.15 GB & Walrus FP32 \citep{mccabe2025walrus} & Same GPU & Mean VRMSE 0.0077 vs 0.6770 & 22.06 & 36,274.7 & $1{,}644\times$ \\
    \bottomrule
  \end{tabularx}
\end{table}

In Lagrangian particle and granular dynamics, NOMUS-preview combines high accuracy with fast delivery under strong contact and large deformation across thousands to tens of thousands of particles. On the WorldParticle 3D dam break benchmark W01 \citep{worldparticle2026}, all 20 held-out cases achieve lower position and velocity MSE than the BF16 baseline while completing 599-frame FP64 delivery $5.51\times$ to $5.89\times$ faster. Across 800-step Deep Lagrangian rollouts (W06 and W07), both error metrics remain lower while end-to-end speedups increase to $11.20\times$ and $12.12\times$. On granular collapse and MPM benchmarks, Sand-3D (G01) reaches $172\times$ to $345\times$ speedup over TRACE \citep{trace2026}, and MPM-Verse plasticine with up to 73,441 particles (G03) reduces relative error by roughly one order of magnitude while running $8.89\times$ to $27.28\times$ faster than GIOROM \citep{giorom2026}. On LagrangeBench Taylor-Green vortex (L01), worst relative $L_2$ remains $7.98\times 10^{-5}$ across 165 frames at a $1.58\times$ speedup over GNS \citep{toshev2023lagrangebench,sanchezgonzalez2020gns}.

In continuous-field PDE, fluid, and porous media tasks, the framework maintains tight error control on both regular grids and large volumetric multiphase fields. On PDEBench circular dam break F01, NOMUS-preview holds worst relative $L_2$ across 18,200 scored frames to $2.34\times 10^{-8}$ at $2.70\times$ to $3.66\times$ the speed of official FNO \citep{takamoto2022pdebench,li2021fno}. On nonlinear diffusion-sorption F02 across 1,000 unseen parameter instances, worst-frame relative $L_2$ relative to an independent LSODA solver \citep{petzold1983lsoda} reaches $5.60\times 10^{-6}$ with a $15.68\times$ warm-batch speedup, while the initial batch including full setup finishes in 5.411 s. Both 1D reaction-diffusion F03 and $512^2$ periodic Euler flow T14 sustain $8\times$ to $10\times$ speedups alongside large error reductions, and the paired comparison T15 against deterministic Lola BF16 \citep{rozet2025lola} achieves $6.11\times$ to $7.16\times$. Across porous media and engineering meshes, PoreML $256^3$ 3D displacement R02 delivering 42.95 GB of FP64 tensors per case runs $4.74\times$ to $6.19\times$ faster than UNet3D FP16 \citep{poreml2026}. Darcy pressure field R12 achieves $3.02\times$ speedup over full MoNo \citep{mono2026} with lower error on all 200 cases, and 6,470-bus AC power flow R08 converges accurately across all four varying physical fields on 352 held-out requests \citep{lin2024powerflownet}.

\begin{figure}[t!]
  \centering
  \includegraphics[width=0.96\textwidth]{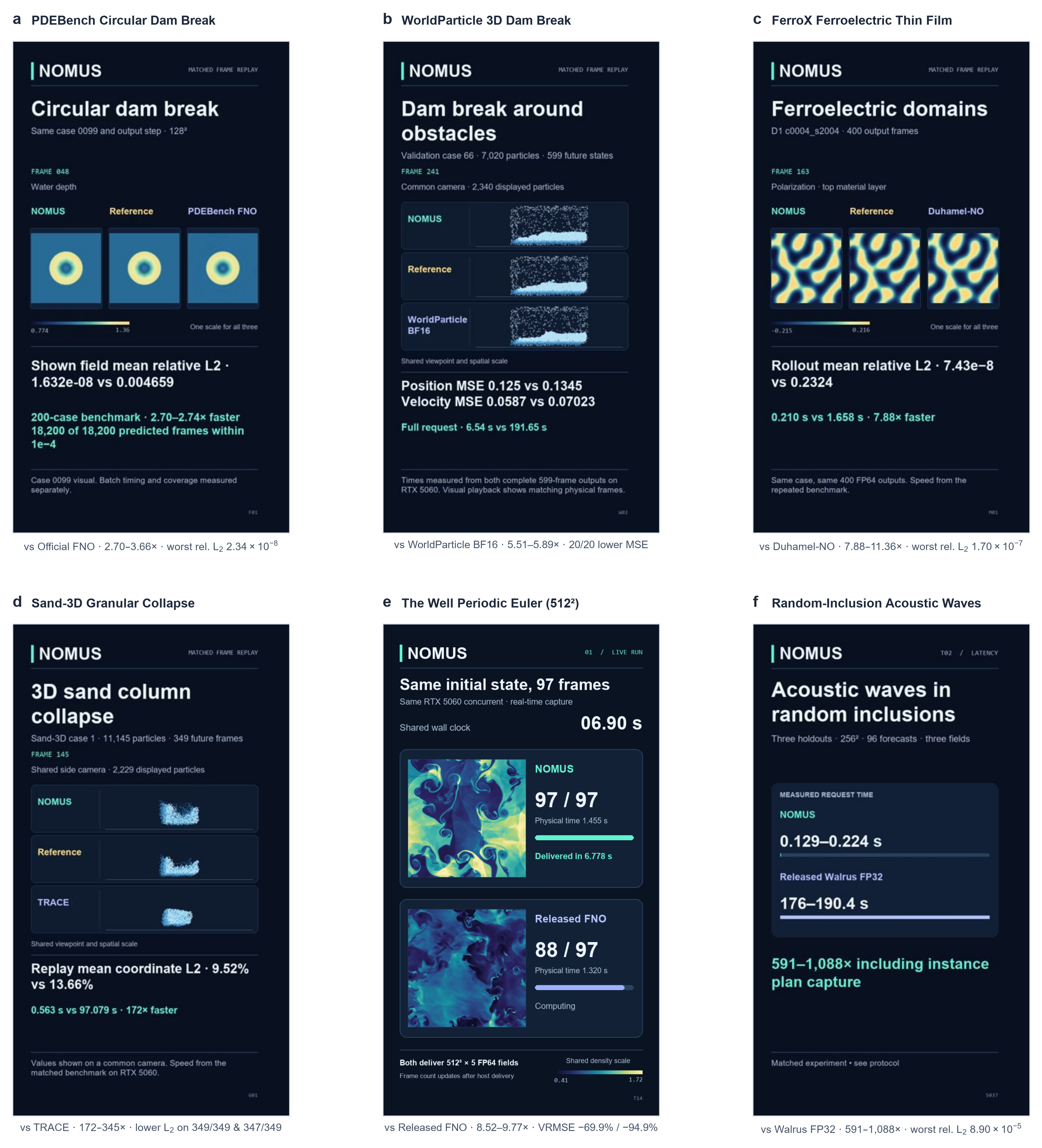}
  \caption{Six-domain visual and quantitative comparison under single-GPU NVIDIA RTX 5060 complete FP64 delivery. Panels a through f compare PDEBench circular dam break F01, WorldParticle 3D dam break W01, FerroX ferroelectric thin film M01, Sand-3D granular collapse G01, The Well periodic Euler flow T14, and random-inclusion acoustic waves T02.}
  \label{fig:visual_gallery}
\end{figure}

\begin{figure}[t!]
  \centering
  \includegraphics[width=0.96\textwidth]{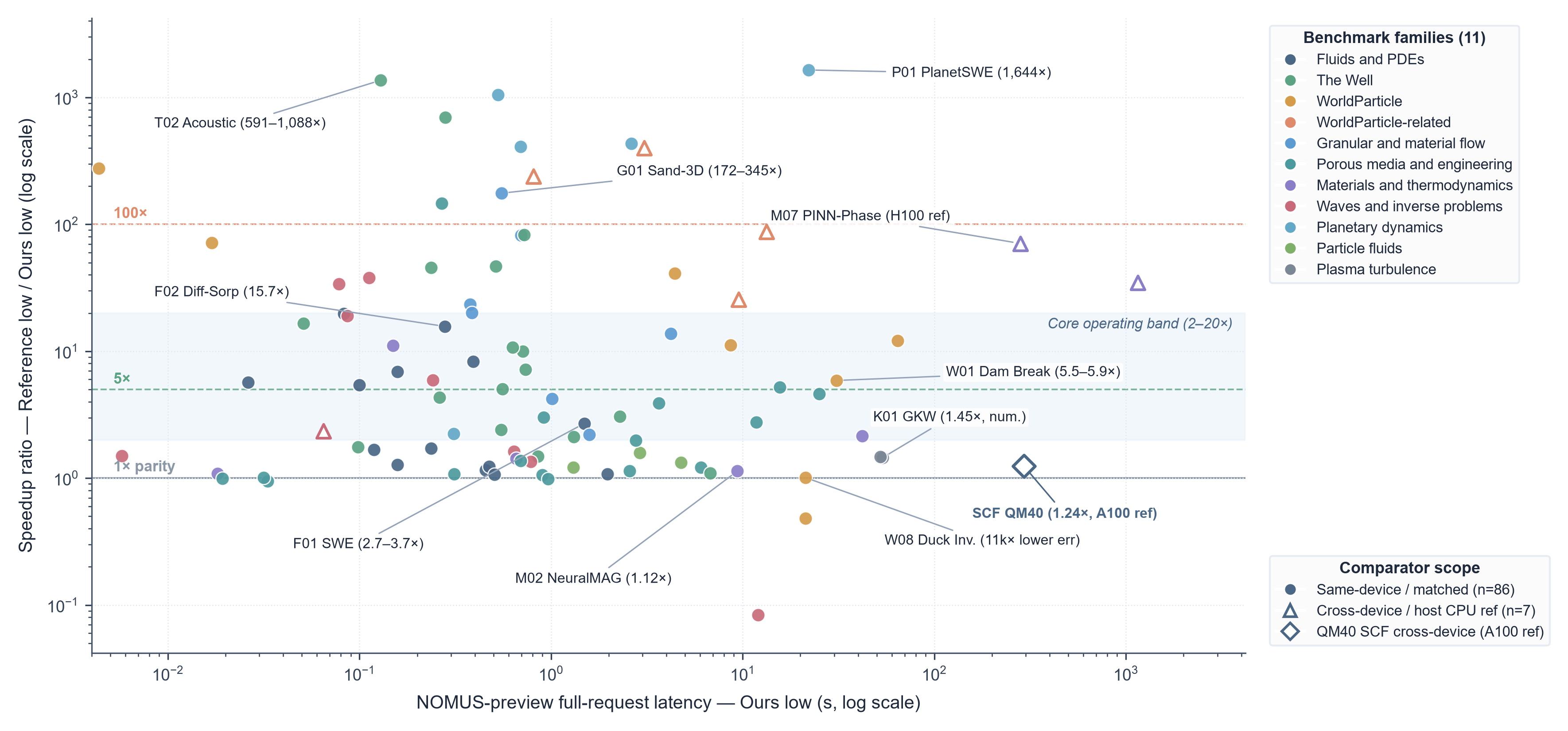}
  \caption{Full-request latency versus speedup ratio across measured operating points on a log-log scale. Filled circles correspond to 86 same-device or matched comparisons, hollow triangles correspond to 7 cross-device or host-CPU reference contexts, and the hollow diamond marks the cross-device QM40 12-heavy-atom DFT and SCF aggregate comparison against published A100 timings at $1.24\times$, with most points lying inside the $2\times$ to $20\times$ operating band.}
  \label{fig:scatter}
\end{figure}

Materials physics, wave propagation, planetary evolution, and plasma turbulence test complex constitutive laws, spectral wavefields, and stiff numerical collaboration. FerroX ferroelectric thin films M01 (worst relative $L_2$ of $1.70\times 10^{-7}$ over 1,600 frames) and random-inclusion acoustic waves T02 (worst relative $L_2$ of $8.90\times 10^{-5}$ across 864 frame-fields) run $7.88\times$ to $11.36\times$ and $591\times$ to $1{,}088\times$ faster than their baselines. NeuralMAG bilayer magnetization M02 delivers 5.03 GB FP64 per case at worst relative $L_2$ of $1.62\times 10^{-7}$, where host transfer bandwidth and 3D FFT cost bound speedup to $1.12\times$. Across 1,002-frame PlanetSWE evolution P01, mean VRMSE falls to 0.0077 at a $1{,}644\times$ speedup over Walrus FP32 \citep{mccabe2025walrus}, while the 32-frame BF16 prefix comparison P03 attains $1{,}046\times$. Against the strong numerical baseline on five-window GKW R239 gyrokinetic turbulence K01 \citep{paischer2025gyroswin}, NOMUS-preview holds worst relative $L_2$ to $7.25\times 10^{-5}$ relative to high-order DOP853 while reducing full-request runtime by 30.97\% compared with fused DOPRI5 \citep{dormand1980dopri5}. Same-frame visual comparisons across six physical domains (F01, W01, M01, G01, T14, and T02) confirm accurate recovery of shock fronts, free-surface splashes, ferroelectric domain walls, and scattered wavefields (Figure~\ref{fig:visual_gallery}).

\subsection{Parameter Inversion and Inverse Design Applications}
\label{sec:exp_inverse}

\begin{figure}[t!]
  \centering
  \includegraphics[width=0.96\textwidth]{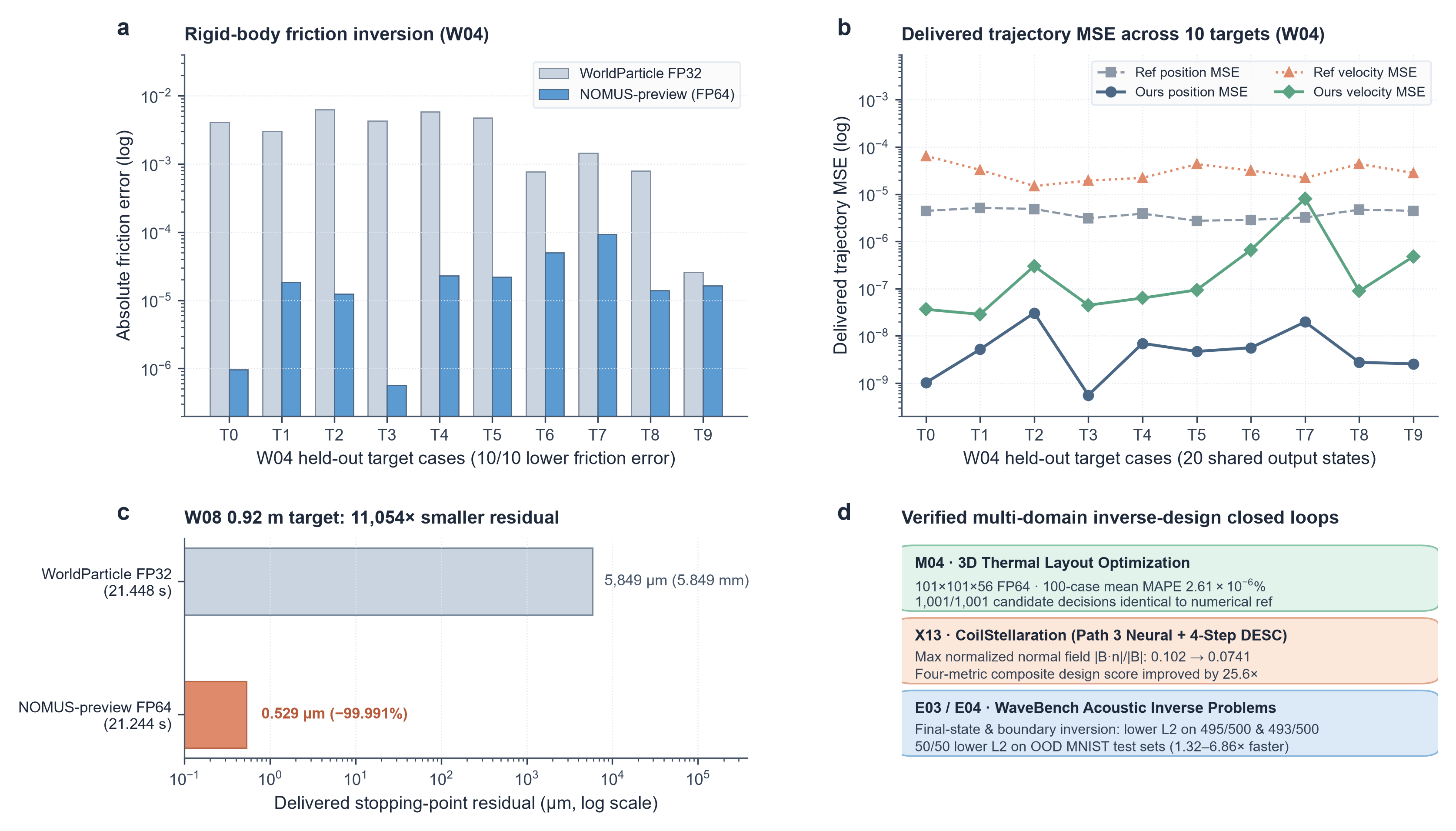}
  \caption{Closed-loop verification of parameter inversion and inverse design accuracy. Panel a compares absolute friction inversion error across all 10 held-out targets in W04. Panel b compares delivered position and velocity trajectory MSE across 20 shared output states in W04. Panel c presents the 11,054-fold stopping-point residual reduction on the 0.92 m target W08. Panel d summarizes verified closed-loop metrics for 3D thermal layout optimization M04, stellarator coil refinement X13, and WaveBench acoustic inverse problems E03 and E04.}
  \label{fig:inverse}
\end{figure}

Closed-loop parameter inversion and inverse design benchmarks verify downstream precision across rigid-body mechanics, wavefields, fusion coils, and thermal management (Figure~\ref{fig:inverse}). In rigid-body sliding friction inversion W08 and W04 \citep{worldparticle2026,worldparticle2026inv}, targeting the 0.92 m benchmark stopping point from Figure 13 of \citet{worldparticle2026}, NOMUS-preview lowers delivered stopping-point residual from 5.849 mm for WorldParticle FP32 to 0.529 $\mu$m, an 11,054-fold reduction at matched warm query time (21.244 s versus 21.448 s, with response table and CUDA Graph setup timed separately in Appendix~\ref{app:protocol}). Across all 10 held-out targets in W04, trajectory MSE, absolute friction error, and stopping-point residual improve on 10 out of 10 targets, with 4 out of 10 finishing faster end-to-end.

In wavefield inversion and geometric optimization, WaveBench final-state pressure inversion E03 and boundary-data inversion E04 outperform FNO baselines on 495 out of 500 and 493 out of 500 standard cases, as well as on all 50 out of 50 OOD MNIST test cases, while running $1.32\times$ to $6.86\times$ faster \citep{liu2024wavebench}. On CoilStellaration stellarator coil refinement X13 \citep{coilstellaration2026}, the Path 3 hybrid pipeline pairs neural initialization with four DESC refinement iterations to lower maximum normalized normal-field error from 0.102 to 0.0741 and improve the four-metric composite design score by $25.6\times$, taking 12.06 s compared with 1.006 s for a standalone MLP. On 3D thermal layout optimization M04 (Figure~\ref{fig:inverse}), NOMUS-preview attains a 100-case mean MAPE of $2.6053\times 10^{-6}\%$ on steady volumetric temperature fields and achieves 100\% decision agreement with numerical references across all 1,001 candidate evaluations \citep{yu2025deepoheatv1}.

\subsection{Accuracy-Latency Trade-Offs, Operating Boundaries, and Cross-Device Context}
\label{sec:exp_tradeoff}

\begin{figure}[t!]
  \centering
  \includegraphics[width=0.96\textwidth]{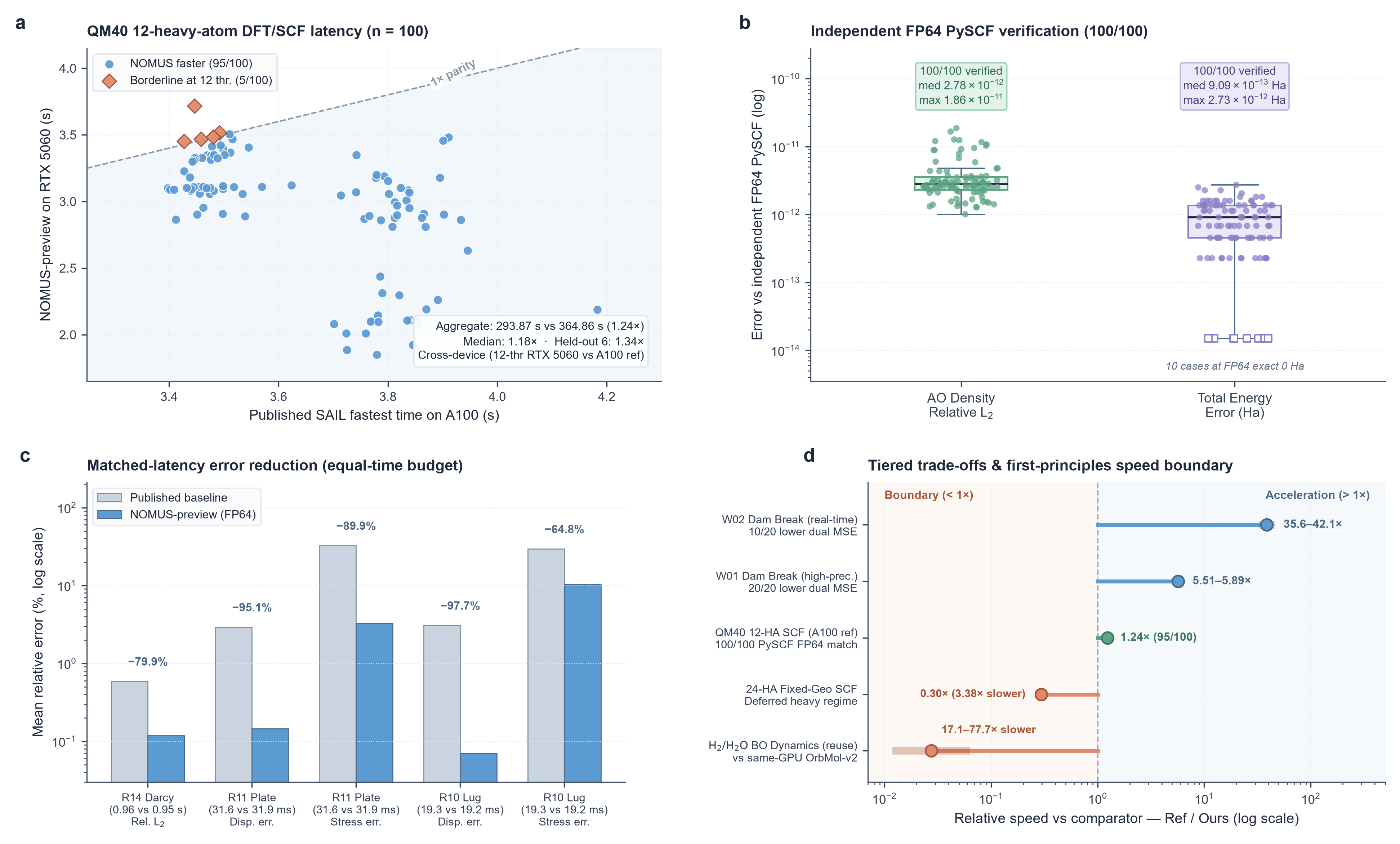}
  \caption{Per-molecule QM40 DFT and SCF measurements and accuracy-latency operating boundaries. Panel a compares per-molecule latency across 100 12-heavy-atom QM40 molecules on RTX 5060 against published SAIL A100 fastest timings, with 95 out of 100 cases in the acceleration region and a $1.24\times$ aggregate ratio. Panel b presents independent FP64 PySCF verification across all 100 molecules for atomic-orbital density relative $L_2$ and total energy error. Panel c compares matched-latency error reductions on R14, R11, and R10. Panel d contrasts tiered throughput-accuracy trade-offs (W02 and W01) and positive 12-heavy-atom SCF speed against slowdowns in 24-heavy-atom SCF and Born-Oppenheimer molecular dynamics.}
  \label{fig:scf_tradeoff}
\end{figure}

Beyond the speedup-dominant cases in Table~\ref{tab:main_results}, the complete 98-point suite and microscopic electronic structure screening delineate clear accuracy-latency trade-offs and operating boundaries (Figure~\ref{fig:scf_tradeoff}). NOMUS-preview supports substantial error reduction at equal latency as well as budget-aware tier switching. On Darcy flow R14, mean relative $L_2$ error drops by 79.9\% within 11 ms of the MoNo baseline \citep{mono2026}, while on GeoPINONet perforated plate R11 and lug R10 \citep{geopinonet2026}, equal-latency execution lowers displacement and stress errors by roughly one order of magnitude across all 80 test combinations. On WorldParticle dam break, execution switches cleanly between a real-time tier W02 ($35.6\times$ to $42.1\times$ speedup with 10 out of 20 cases leading in both MSE metrics) and a high-precision tier W01 ($5.51\times$ to $5.89\times$ speedup with all 20 out of 20 cases leading). Workload bottlenecks also appear clearly in memory-bound and search-heavy tasks, where NeuralMAG M02 settles at $1.12\times$ under 5.03 GB FP64 transfer and 3D FFT cost, and high-depth inversion searches in W04 (6 out of 10 slower) together with hybrid coil refinement X13 exchange runtime for higher accuracy.

Microscopic first-principles screening further clarifies the operating limits of the numerical collaboration engine (configuration details appear in Appendix~\ref{app:first_principles}). Across 100 fixed-geometry 12-heavy-atom QM40 molecules at the B3LYP/def2-SVP level, frozen atomic-orbital grid caching, overlapped CPU and GPU preparation, and bounded streamed CUDA density fitting pass independent FP64 PySCF verification on all 100 molecules, yielding maximum atomic-orbital density relative $L_2$ of $1.86\times 10^{-11}$ and maximum total energy difference of $2.73\times 10^{-12}$ Ha. Under a uniform 12-thread RTX 5060 configuration, 95 out of 100 molecules complete faster than the fastest published A100 request time of SAIL \citep{sail2026}. Aggregate runtime reaches 293.87 s versus 364.86 s ($1.24\times$, median $1.18\times$, and $1.34\times$ on six held-out molecules at 16.792 s versus 22.566 s), while the five borderline molecules run faster in 10 out of 10 isolated 16-thread paired retests. Because hardware platforms and preparation scopes differ, this SCF comparison is isolated in Table~\ref{tab:cross_device}. On larger molecules, runtime slows relative to published baselines, with 24-heavy-atom SCF running $3.38\times$ slower and 70-heavy-atom dense factor preparation alone exceeding published total runtime by $2.20\times$. On short Born-Oppenheimer molecular dynamics trajectories of $\mathrm{H_2}$ and $\mathrm{H_2O}$ at the $\omega\text{B97M-V/def2-TZVPD}$ level, strict CPU FP64 DFT runs $54.3\times$ to $220.7\times$ slower than same-GPU OrbMol-v2 \citep{orbital2025orbmol}. Enabling nuclear-displacement-threshold electronic state reuse cuts runtime by $2.9\times$ to $3.2\times$ at force errors of $4.16\times 10^{-6}$ to $4.23\times 10^{-6}$, yet remains $17.1\times$ to $77.7\times$ slower, confirming that lightweight learned interatomic potentials continue to dominate high-frequency potential energy evaluation on small molecules. Additional integrated microscopic operators covering FMO open-quantum Bohr-frequency block propagation, 1D and 3D real-time TDDFT, and bounded Krylov electron-nuclear evolution pass same-equation numerical verification and are documented in Appendix~\ref{app:first_principles}.

Table~\ref{tab:cross_device} isolates seven cross-device reference contexts covering QM40 SCF against published A100 timings \citep{sail2026}, large-scale PINN-Phase grain evolution M07 and M08 against published H100 timings \citep{pinnphase2026}, and independent particle and molecular reconstructions X09 through X12 against remote CPU baselines \citep{worldparticle2026}. Because hardware platforms and preparation boundaries differ, these entries provide multi-scale context only and are excluded from the same-GPU speedup summary in Table~\ref{tab:main_results}.

\begin{table}[tbp]
  \centering
  \caption{Cross-device large-scale evolution and first-principles reference contexts. Due to distinct hardware platforms, these entries are reported separately and excluded from the same-GPU speedup statistics in Table~\ref{tab:main_results}.}
  \label{tab:cross_device}
  \scriptsize
  \setlength{\tabcolsep}{5pt}
  \begin{tabularx}{\textwidth}{@{}l >{\raggedright\arraybackslash}p{3.2cm} >{\raggedright\arraybackslash}p{2.5cm} >{\raggedright\arraybackslash}X r r@{}}
    \toprule
    ID & Task and Scale & Reference and Hardware & Accuracy and Completeness & Ours RTX 5060 (s) & Ref (s) \\
    \midrule
    SCF & QM40 12-heavy-atom fixed-geometry DFT/SCF, 100 molecules, B3LYP/def2-SVP & SAIL fastest published A100 \citep{sail2026} & 100/100 pass independent FP64 PySCF, density rel. $L_2 \le 1.86\times 10^{-11}$, 95/100 faster & 293.87 (12-thr sum) & 364.86 (A100 sum) \\
    M07 & PINN-Phase grain evolution, $240^3$, 1,000 grains, 13,500 steps & Published PINN-Phase H100 \citep{pinnphase2026} & Worst volume-vector rel. $L_2$ $6.70\times 10^{-14}$, 804 extinction events matched & 280.75 & 19,828.47 \\
    M08 & PINN-Phase grain evolution, $416^3$, 5,000 grains, 5,000 steps & Published PINN-Phase H100 \citep{pinnphase2026} & 5,001 volume states tightly matched, 2,111 extinction events matched & 1,154.66 & 40,208.3 \\
    X09 & Independent sand pile, 10,014 particles, 400 steps, 192.27 MB FP64 & WorldParticle CPU \citep{worldparticle2026} & Position and velocity MSE $2.39\times 10^{-6}$ and $6.85\times 10^{-6}$ & 9.508--9.667 & 243.3 \\
    X10 & Independent non-Newtonian ramp, 9,988 particles, 250 steps, 119.86 MB FP64 & WorldParticle CPU \citep{worldparticle2026} & Position and velocity MSE $4.88\times 10^{-6}$ and $1.52\times 10^{-5}$ & 13.344--13.568 & 1,161.98 \\
    X11 & Small molecular dynamics reconstruction, 2,065 atoms, 10,000 microsteps & WorldParticle CPU \citep{worldparticle2026} & 100/100 sampled FP64 states delivered intact & 0.807 & 192.833 \\
    X12 & Larger molecular dynamics reconstruction, 6,378 atoms, 10,000 microsteps & WorldParticle CPU \citep{worldparticle2026} & 100/100 sampled FP64 states delivered intact & 3.06 & 1,222.266 \\
    \bottomrule
  \end{tabularx}
\end{table}

\section{Roadmap}
\label{sec:roadmap}

Subsequent development of NOMUS toward a universal physical foundation model progresses across three sequential stages.

Joint pretraining and full-dimensional backbone verification for the 3B-parameter NOMUS-preview architecture form the immediate stage. This effort constructs a unified physical corpus spanning six to eight core physical disciplines, 2D and 3D multi-representation datasets, millions of temporal trajectory segments, and strictly isolated OOD and unseen-resolution test suites. Using this corpus, we complete five-stage progressive joint training of the 24-layer Hybrid Physics Backbone (Section~\ref{sec:method_decoding}) and expand evaluation across long-horizon conservation drift and cross-resolution transfer.

Sparse capacity scaling then advances the architecture to NOMUS-MoE with 18B total parameters and 3B to 3.5B active parameters per forward pass. Building on the unified latent space and cross-domain representations established earlier, this stage adopts sparse gated mixture-of-experts design \citep{fedus2022switch} across 28 layers comprising 24 mixture-of-experts layers and 4 dense layers. Each sparse layer houses 16 experts under Top-2 dynamic routing, maintains the 2,048 hidden dimension and 6,144 intermediate SwiGLU expert width, and retains a shared computation branch so cross-domain capacity adapts dynamically to physical state, spatial scale, and dynamical regime.

System-level scaling subsequently extends the runtime to multi-GPU distributed execution, end-to-end differentiable inverse design, and a unified physical reward platform. Scaling sparse spatial indices and mixed-precision execution across multiple accelerators supports ultra-large coupled multi-physics workloads while providing unified physical reward evaluation interfaces for autonomous scientific discovery in materials, energy systems, and complex engineering devices.

\section{Conclusion}
\label{sec:conclusion}

We presented NOMUS-preview, a unified physical computation framework coupling an approximately 3B-parameter neural physics foundation model with a multi-path numerical collaboration engine. By preserving mesh topology and particle adjacency within a unified latent space, advancing dynamics through a 24-layer four-branch hybrid physics backbone, and pairing state decoding with physics consistency modules and residual and uncertainty diagnostics, the architecture addresses cross-representation physical modeling within one coherent network. At runtime, two-stage physics-aware routing integrates parameterized response reuse, residual-localized numerical refinement, adaptive time integration, and a multi-stream mixed-precision GPU runtime to balance throughput with strict accuracy guarantees. Evaluation across 11 benchmark families and 98 operating points on a single consumer GPU under full FP64 host delivery validates forward simulation and closed-loop parameter inversion across diverse physical domains, while fixed-geometry molecular DFT and SCF testing and Born-Oppenheimer dynamics screening establish microscopic performance and operating boundaries. Together, these architectural designs and empirical findings outline a practical systems path toward universal physical foundation models that unite cross-domain generalization with deterministic scientific accuracy.

\FloatBarrier
\bibliographystyle{plainnat}
\bibliography{references}

\clearpage
\appendix
\section{Evaluation Protocol and Hardware Configuration}
\label{app:protocol}

All same-device experiments in Section~\ref{sec:experiments} run on a single consumer workstation equipped with an NVIDIA RTX 5060 GPU. To eliminate thermal drift and ordering bias against official published checkpoints, each matched pair executes in alternating forward and reverse order on the identical hardware setup.

Full-request latency records elapsed wall-clock time from request receipt until every predicted physical field or particle trajectory resides in host memory in FP64 precision, including required filesystem synchronization and SHA-256 integrity checks specified by each benchmark contract. One-time initialization steps are logged separately from warm request latency. Representative initialization timings include the 5.411 s first-batch total on nonlinear diffusion-sorption F02 versus 0.279 s warm-batch latency, alongside the 265.61 s response table preparation and 9.68 s CUDA Graph capture logged separately for rigid-body friction inversion W08 and W04. Same-GPU neural comparisons, same-GPU numerical comparisons, and cross-device references remain strictly segregated throughout all main tables and figures.

\section{Summary Across Eleven Benchmark Families}
\label{app:families}

Table~\ref{tab:app_families} summarizes all 98 operating points from the macroscopic benchmark suite across the 11 physical evaluation families, listing spatial representations, total operating-point counts, same-device matched counts, identifier ranges, and primary baseline references. Beyond the 18 representative same-GPU tasks reported in Table~\ref{tab:main_results}, the suite includes equal-latency operating points such as AgentFEM bracket load sweeps R09 \citep{agentfem2025bracket}, GeoPINONet lug and perforated plate benchmarks R10 and R11 \citep{geopinonet2026}, and Darcy equal-latency R14 \citep{mono2026,pano2026}. The suite also encompasses forced vorticity SpectraNet F11 and F12 \citep{spectranet2025}, real-world measured dynamics RealPDEBench F13 \citep{hu2026realpdebench}, urban wave propagation RayProNet X05 \citep{cao2024raypronet}, external vehicle aerodynamics DrivAerML X03 \citep{ashton2024drivaerml}, and frequency-domain Overthrust seismic wavefields X02 \citep{zou2023helmholtz}.

\begin{table}[htbp]
  \centering
  \caption{Summary of all 11 macroscopic physical benchmark families totaling 98 measured operating points, excluding the separate microscopic QM40 SCF extension.}
  \label{tab:app_families}
  \scriptsize
  \setlength{\tabcolsep}{4pt}
  \begin{tabularx}{\textwidth}{@{} >{\raggedright\arraybackslash}p{3.1cm} >{\raggedright\arraybackslash}p{2.7cm} r r l >{\raggedright\arraybackslash}X@{}}
    \toprule
    Benchmark Family & Spatial Representation & Total & Same-Dev. & IDs & Primary References \\
    \midrule
    Fluids and PDEs & Regular grid & 16 & 16 & F01 to F14 & \citet{takamoto2022pdebench,spectranet2025,hu2026realpdebench} \\
    The Well & Regular grid & 18 & 18 & T01 to T17 & \citet{ohana2024thewell,rozet2025lola,mccabe2025walrus,hypde2026} \\
    Porous media and engineering & Grid and unstructured mesh & 16 & 16 & R01 to R14 & \citet{poreml2026,mono2026,pano2026,agentfem2025bracket,geopinonet2026,lin2024powerflownet} \\
    WorldParticle & Lagrangian particles & 9 & 9 & W01 to W09 & \citet{worldparticle2026,worldparticle2026inv} \\
    Materials and thermodynamics & Regular grid and 3D volume & 9 & 7 & M01 to M09 & \citet{duhamel2026no,yu2025deepoheatv1,liu2023deepoheat,cai2024neuralmag,pinnphase2026} \\
    Waves and inverse problems & Grid and spectral & 9 & 8 & E01 to X13 & \citet{liu2024wavebench,picflow2026,zou2023helmholtz,cao2024raypronet,coilstellaration2026} \\
    Granular and material flow & Particles and MPM & 7 & 7 & G01 to X08 & \citet{trace2026,giorom2026,choi2024designsafe} \\
    Planetary dynamics & Regular spherical grid & 5 & 5 & P01 to P05 & \citet{mccabe2025walrus,hypde2026} \\
    WorldParticle-related & Particle and atomistic & 4 & 0 & X09 to X12 & \citet{worldparticle2026} \\
    Particle fluids & SPH particles & 3 & 3 & L01 to L03 & \citet{toshev2023lagrangebench,sanchezgonzalez2020gns} \\
    Plasma turbulence & High-dimensional spectral & 2 & 2 & K01 to K02 & \citet{paischer2025gyroswin,dormand1980dopri5} \\
    \bottomrule
  \end{tabularx}
\end{table}

\section{First-Principles DFT and Molecular Dynamics Configuration}
\label{app:first_principles}

The microscopic electronic structure extension tests 100 fixed-geometry 12-heavy-atom molecules (22 to 38 total atoms) from QM40 at the B3LYP/def2-SVP level of theory. Within the Path 1 and Path 4 solver infrastructure in Section~\ref{sec:method_engine}, each request reuses frozen atomic-orbital quadrature blocks, overlaps CPU exchange-correlation grid preparation with GPU density-fitting initialization, and runs bounded streamed CUDA density fitting with FP64 Coulomb reduction. Three-center integrals that fit within device memory budgets remain resident on GPU, whereas larger auxiliary batches stream asynchronously across double-buffered pinned host memory on dual CUDA streams. Every converged density matrix and total energy is checked independently against FP64 PySCF, yielding atomic-orbital density relative $L_2$ errors from $1.01\times 10^{-12}$ to $1.86\times 10^{-11}$ (median $2.78\times 10^{-12}$) and total energy errors up to $2.73\times 10^{-12}$ Ha (median $9.09\times 10^{-13}$ Ha, with 10 molecules matching at exact FP64 zero difference). Under uniform 12-thread runs, 95 out of 100 molecules complete faster than the fastest published A100 request time of SAIL \citep{sail2026}, totaling 293.870 s versus 364.862 s ($1.24\times$ aggregate, $1.18\times$ median). In isolated paired 16-thread retests of the five borderline molecules, all 10 paired trials complete faster (15.163 s versus 17.305 s).

Scaling tests on larger fixed-geometry molecules measure a $3.38\times$ slowdown at 24 heavy atoms and a $2.20\times$ preparation-only excess over published total runtime at 70 heavy atoms. On short Born-Oppenheimer molecular dynamics trajectories of $\mathrm{H_2}$ and $\mathrm{H_2O}$ at the $\omega\text{B97M-V/def2-TZVPD}$ level, strict CPU FP64 DFT runs $54.3\times$ to $220.7\times$ slower than same-GPU OrbMol-v2 \citep{orbital2025orbmol}. Activating nuclear-displacement-threshold electronic state reuse cuts DFT runtime by $2.9\times$ to $3.2\times$ at force errors of $4.16\times 10^{-6}$ to $4.23\times 10^{-6}$, leaving a $17.1\times$ to $77.7\times$ gap relative to the lightweight interatomic potential. Three additional microscopic operators integrated into the numerical solver suite pass same-equation numerical reference checks, namely FMO 7-site, 8-site, and 24-site open-quantum Bohr-frequency block propagation, 1D and 3D real-time TDDFT with CUDA Graph replay, and bounded Krylov electron-nuclear evolution. These operators are logged as verified numerical capabilities because matched public deep-model timings under identical equations are not yet available.

\section{Architecture Specification and GPU Runtime Parameters}
\label{app:runtime}

Table~\ref{tab:app_arch} compiles the architectural specification of the NOMUS-preview neural core alongside the system configuration of the unified GPU computation runtime described in Section~\ref{sec:method}.

\begin{table}[htbp]
  \centering
  \caption{Core architectural specification of NOMUS-preview and unified GPU runtime configuration.}
  \label{tab:app_arch}
  \scriptsize
  \setlength{\tabcolsep}{4.5pt}
  \begin{tabularx}{\textwidth}{@{} >{\raggedright\arraybackslash}p{3.0cm} >{\raggedright\arraybackslash}p{3.5cm} >{\raggedright\arraybackslash}X@{}}
    \toprule
    Subsystem & Component & Specification and Configuration \\
    \midrule
    Input and Encoding & Seven-tuple request and 6 encoders & $\mathcal{X} = (G, S_0, B, M, F, E, T)$; Field, Mesh, Particle, Geometry, Material, and Condition encoders \\
    Unified Latent Space & Topology-preserving projection & Hidden dimension 2,048 ($Z \in \mathbb{R}^{N\times 2048}$); semantic groups $Z_s, Z_p, Z_m, Z_d$ with intact mesh edges and particle adjacency \\
    Hybrid Physics Backbone & 24 homogeneous blocks ($\approx$3B) & RMSNorm; parallel Neural Operator (Spectral, Graph, Particle), 16-head Spatial Attention (128 dim/head), Temporal SSM, Physics Coupling \\
    Fusion and Feed-Forward & Gated residual and SwiGLU & Dynamic gates $g_o, g_a, g_s, g_p$; SwiGLU intermediate width 6,144 projected back to 2,048 \\
    Decoding and Consistency & 5 decoders, 5 consistency, 2 heads & Field, Mesh, Particle, Spectral, Dynamics decoders; Conservation, Constitutive, Hamiltonian, Dissipation, Residual Correction; Residual and Uncertainty heads \\
    Computation Engine & Four paths and adaptive ODEs & Path 1 Response Reuse, Path 2 Neural, Path 3 Neural plus Solver, Path 4 Numerical Solver; DOPRI5, DOP853, LSODA, Implicit Euler, BDF, Symplectic \\
    GPU Runtime & Memory, streams, and precision & Resident NCHW/NDHWC, CSR, SoA, Uniform Grid, Spatial Hash, Cell-linked List, BVH; Compute, pinned Transfer, Validation streams; CUDA Graph replay; BF16/FP32 to FP64 \\
    \bottomrule
  \end{tabularx}
\end{table}

\end{document}